\documentclass[11pt]{article}
\usepackage[margin=1in]{geometry}
\usepackage{amsmath,amssymb,amsfonts}
\usepackage{booktabs}
\usepackage{graphicx}
\usepackage{hyperref}
\usepackage[numbers,sort&compress]{natbib}
\usepackage{microtype}
\usepackage{xcolor}

\graphicspath{{figures/}}

\hypersetup{
  colorlinks=true,
  linkcolor=blue!60!black,
  citecolor=blue!60!black,
  urlcolor=blue!60!black
}

\title{\textbf{From Contrastive Embeddings to Generative Manifolds:}\\Vocabulary-Free Output Heads for Small Language Models}

\author{
  Nihal Gazi\\
  \texttt{https://github.com/nihal-gazi/IsoLM} \quad|\quad \texttt{https://huggingface.co/NihalGazi}
}

\date{}

\begin{document}
\maketitle

\begin{abstract}
Small Language Models (SLMs) with large word-level vocabularies spend 50\%--94\% of their parameters on randomly initialized token embedding and unembedding matrices ($V \times d$). This vocabulary tax balloons memory footprints on compact models and starves tail words of gradient signal, causing rare-word perplexity to explode. We introduce \textbf{IsoLM} (\emph{Isotropic Language Model}), which replaces free lexical lookup parameters with a frozen semantic manifold extracted once from a pretrained contrastive encoder (\texttt{google/embeddinggemma-2}). Because raw contrastive embeddings collapse into a narrow anisotropic cone, naive cosine prediction performs poorly; applying float32 Zero-Phase Component Analysis (ZCA) whitening together with $\ell_2$ hypersphere normalization, learned logit temperature, a lightweight semantic adapter, and an embedding-conditioned bias MLP converts the static encoder geometry into an expressive predictive manifold. Across TinyStories ($1\text{M}$--$180\text{M}$ tokens, $V=24\text{k}$), a $4.77\text{M}$-parameter IsoLM Pure 2L model outperforms a $4.6\times$ larger Scratch 2L baseline ($22.00\text{M}$ params) on overall validation perplexity ($5.53$ vs.\ $5.60$), top-1 accuracy ($58.25\%$ vs.\ $57.57\%$), and tail rare-word perplexity ($21{,}440.8$ vs.\ $32{,}060{,}876.2$, a $1{,}495\times$ reduction). On WikiText-103 ($V=100\text{k}$, $40\text{M}$ tokens), Pure IsoLM holds constant $4.77\text{M}$ trainable parameters ($16.9\times$ smaller than Scratch $80.44\text{M}$) while improving top-1 accuracy ($32.67\%$ vs.\ $31.94\%$) and rare-word perplexity by $75.5\times$. In controlled $4$-layer ($d=512$, $V=30\text{k}$) evaluations, adding symmetric adapters and structural overrides (\texttt{InOutStruct128}, $15.67\text{M}$) narrows the closed test gap to $1.77$ PPL ($56.14$ vs.\ $54.37$) with $2.8\times$ fewer parameters, while a tiny rank-$32$ hybrid lexical residual (\texttt{HybridLex32}, $16.66\text{M}$) decisively beats Scratch ($43.60\text{M}$) on WikiText-103 official test ($47.14$ vs.\ $54.37$ PPL; $31.01$ at $40\text{M}$ tokens). Finally, dynamic zero-shot encoding of unseen words boosts BLiMP 6-suite syntactic accuracy from $54.3\%$ (Scratch) to $70.0\%$ (Pure) and $76.5\%$ (HybridLex32) without retraining.
\end{abstract}

\section{Introduction}
Language modeling capacity is typically bounded either by Transformer depth and width or, at small scales, by the discrete vocabulary interface \citep{press2017using,baevski2019adaptive}. Even when Transformer blocks themselves occupy fewer than $5\text{M}$ parameters, expanding from $V=10\text{k}$ to $V=100\text{k}$ words causes learned embedding and linear softmax heads to dominate parameter counts ($11.23\text{M} \to 80.44\text{M}$ in a 2-layer $d=384$ model). Furthermore, standard maximum likelihood training over a free discrete vocabulary creates two structural pathologies:
\begin{enumerate}
    \item \textbf{Tail starvation and representation degeneration:} Under Zipfian word distributions, rare tokens ($\le 15$ occurrences) receive noisy gradient updates and suffer representation collapse toward an anisotropic cone \citep{gao2019representation,ethayarajh2019contextual}.
    \item \textbf{Closed-world inflexibility:} Adding an unseen entity, technical noun, or domain synonym after training requires expanding $W_{\text{emb}}$ and finetuning.
\end{enumerate}

Rather than learning independent word directions from scratch or running slow online teacher-logit knowledge distillation at every step, we ask a geometric question: \emph{Can the pre-organized concept manifold of a frozen contrastive text encoder (\texttt{EmbeddingGemma-2}}~\citep{vera2026embeddinggemma2}\emph{) serve directly as both input geometry and unembedding target for a causal SLM?}

Directly substituting raw contrastive vectors fails due to severe anisotropy: unrelated words exhibit high baseline cosine similarity in a narrow cone, compressing angular margins. In \textbf{IsoLM}, we remove this cone with float32 ZCA whitening \citep{su2021whitening} over the base vocabulary bank, constrain both Transformer output states and concept targets onto the unit hypersphere $\mathbb{S}^{E-1}$ \citep{kumar2019von}, and equip the head with a learnable scale $\exp(\alpha)$, a zero-initialized residual adapter $\Delta_{\text{word}}(\cdot)$, and an embedding-conditioned bias MLP $b(\mathbf{e}_w)$. Because every head weight is a smooth function of normalized semantic coordinates rather than word IDs, parameter count becomes $O(1)$ with respect to $V$, tail words inherit structural priors from their neighborhood, and unseen out-of-vocabulary (OOV) tokens can be slotted directly at inference time.

\section{Related Work}
\textbf{Geometric Anisotropy and Whitening.} Pretrained language encoders and autoregressive LMs exhibit representation degeneration in narrow cones \citep{gao2019representation,ethayarajh2019contextual}. Post-hoc whitening restores isotropic covariance and improves retrieval separability \citep{su2021whitening}; we show it is equally crucial for turning static contrastive vectors into a stable cross-entropy classification manifold.

\textbf{Continuous Output \& Parameter-Efficient Heads.} Weight tying \citep{press2017using}, adaptive softmax inputs \citep{baevski2019adaptive}, vMF continuous losses \citep{kumar2019von}, and binarized PCA+sign frozen vocabularies \citep{bathula2026embeddings} target vocabulary bottlenecks and representation efficiency. Recent continuous autoregressive architectures such as CALM \citep{shao2025calm} predict dense chunk vectors to reduce decoding steps. IsoLM differs in keeping standard next-token causal decoding while reusing a single frozen multimodal/text contrastive encoder's word manifold \citep{vera2025embeddinggemma,vera2026embeddinggemma2}---including Matryoshka truncation \citep{kusupati2022matryoshka}---via ZCA whitening, residual adapters, and optional low-rank lexical hybrids.

\section{Method: Converting Contrastive Embeddings to Generative Manifolds}
Let $\{w_0, \dots, w_{V-1}\}$ be a closed training vocabulary ($w_0 = \texttt{<UNK>}$) and let $\mathbf{r}_i \in \mathbb{R}^{E}$ ($E=768$) denote length-sorted mean-pooled embeddings extracted once in $bfloat16$ from the text tower of frozen \texttt{google/embeddinggemma-2}.

\subsection{Isotropic Hypersphere Alignment}
To eliminate the global contrastive cone while preserving local orthogonal directions (needed for zero-shot synonym transfer), we fit mean-centering and ZCA whitening strictly in float32 on the vocabulary matrix $R \in \mathbb{R}^{V \times E}$:
\begin{equation}
\boldsymbol{\mu} = \frac{1}{V}\sum_{i=0}^{V-1} \mathbf{r}_i, \qquad \Sigma = \frac{1}{V}(R - \mathbf{1}\boldsymbol{\mu}^\top)^\top(R - \mathbf{1}\boldsymbol{\mu}^\top) = U \Lambda U^\top,
\end{equation}
\begin{equation}
W_{\text{ZCA}} = U (\Lambda_+ + \epsilon I)^{-1/2} U^\top, \qquad \tilde{\mathbf{e}}_i = \frac{(\mathbf{r}_i - \boldsymbol{\mu})^\top W_{\text{ZCA}}}{\|(\mathbf{r}_i - \boldsymbol{\mu})^\top W_{\text{ZCA}}\|_2},
\end{equation}
with $\epsilon = 10^{-3}$ and $\Lambda_+ = \max(\Lambda, 10^{-6})$. Crucially, retaining $(\boldsymbol{\mu}, W_{\text{ZCA}})$ in checkpoint metadata ensures unseen words $u \notin V$ are projected into the exact same manifold coordinate frame at inference time.

\subsection{Pure, In-Out Structural, and Hybrid Lexical Variants}
Given token IDs $x_{1:T}$, an input sequence $\tilde{\mathbf{e}}_{x_t}$ passes through $L$ causal RoPE + SwiGLU Transformer blocks and a projection $\mathbf{p}_t = \operatorname{normalize}(\operatorname{MLP}(\operatorname{RMSNorm}(\mathbf{h}_t))) \in \mathbb{S}^{E-1}$. We study three controlled levels of lexical freedom:
\begin{itemize}
    \item \textbf{Pure IsoLM (\texttt{pure\_eg2}):} Strictly $0$ per-word parameters. Target bank vectors are reshaped by a shared zero-initialized residual adapter, $\mathbf{b}_w = \operatorname{normalize}(\tilde{\mathbf{e}}_w + \Delta_{\text{word}}(\tilde{\mathbf{e}}_w))$, and unigram priors are predicted purely from semantics: $\beta_w = b_{\theta}(\tilde{\mathbf{e}}_w)$. Logits are $\exp(\alpha)\langle \mathbf{p}_t, \mathbf{b}_w\rangle + \beta_w$.
    \item \textbf{InOutStruct (\texttt{inout\_struct128}):} Adds a symmetric $512$-wide input adapter $\Delta_{\text{in}}(\tilde{\mathbf{e}}_w)$ plus explicit input/bias overrides restricted to the top-128 highest-frequency structural tokens (punctuation, articles, stopwords), leaving open-class content words purely semantic.
    \item \textbf{HybridLex32 (\texttt{hybrid\_lex32}):} Adds a tiny zero-initialized rank-$32$ lexical residual $U_{\text{lex}} V_{\text{lex}}$ ($32(V+E)$ parameters) to the output bank for factual/idiom memorization on seen words, zero-padded cleanly when appending unseen OOV embeddings.
\end{itemize}

\section{Experiments}
We evaluate IsoLM across four complementary regimes: (1) architecture, whitening, and teacher-distillation controls on micro-corpora ($1\text{M}$--$2.4\text{M}$ tokens), (2) vocabulary-tax scaling up to $V=100\text{k}$ on WikiText-103 \citep{merity2017pointer}, (3) long-horizon data and tail rare-word scaling on TinyStories ($1\text{M}$--$180\text{M}$ tokens; \citealp{eldan2023tinystories}), and (4) a controlled $4\text{L}$ $d=512$ ablation ladder with external syntax and discourse benchmarks (WikiText-103 test, LAMBADA \citealp{paperno2016lambada}, BLiMP \citealp{warstadt2020blimp}).

\subsection{Geometry Controls and Knowledge Distillation Efficiency}
Across 3 random seeds on Shakespeare, unwhitened/non-EG2 controls substantially trail ZCA-aligned IsoLM: \texttt{CharNgram} ($208.10$), \texttt{Scratch} ($146.33 \pm 3.62$), \texttt{Word2Vec} ($145.06$), \texttt{RandomOrtho} ($123.88$), \texttt{Bathula512} binarized PCA+sign \citep[$108.58 \pm 0.39$;][]{bathula2026embeddings}, \texttt{Gemma3 Hid} ($105.32$), \texttt{EG2 Layer-0} ($104.28$), \texttt{Gemma3 L0} ($94.55$), whereas ZCA \texttt{IsoLM Adapter+BiasMLP} reaches $\mathbf{93.58 \pm 1.07}$ PPL ($92.64$ best single seed). Furthermore, removing hypersphere $\ell_2$ normalization on high-density $4{,}000\text{ tok/word}$ data ($2.4\text{M}$ tokens, $V=600$) degrades perplexity from $7.08$ to $14.17$, while normalized IsoLM ($4.77\text{M}$) clearly beats Scratch ($4.00\text{M}$: $8.07$ PPL). Compared to online distillation baselines, extracting the static EG2 bank takes $2.71\text{s}$ and achieves $1.777$ BPC in $108.9\text{s}$, vs.\ $1.941$ BPC for Scratch and $2.848$ BPC ($1{,}279\text{s}$ train time, $104.5\text{M}$ teacher-student overhead) for online Gemma-3 logit KD. MRL truncation confirms smooth degradation ($768\text{d}=92.76$, $512\text{d}=92.02$ at $14.06\text{ MB}$, $256\text{d}=95.18$, $128\text{d}=113.69$).

\subsection{Vocabulary-Tax Scaling on WikiText-103}
\begin{figure}[t]
\centering
\includegraphics[width=0.95\linewidth]{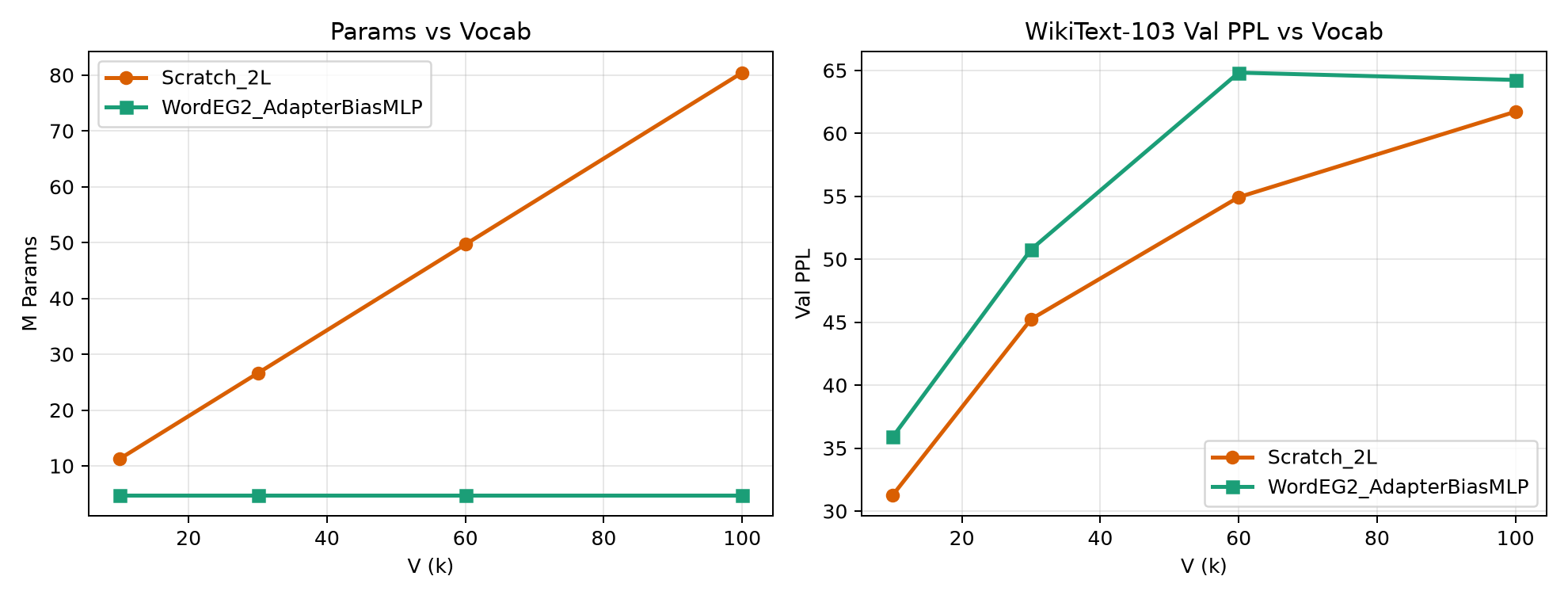}
\caption{Vocabulary-tax scaling on WikiText-103 ($40\text{M}$ tokens): trainable parameters (left) and validation perplexity (right) from $V=10\text{k}$ to $V=100\text{k}$.}
\label{fig:wt_tax}
\end{figure}

Table~\ref{tab:wt_scaling} and Figure~\ref{fig:wt_tax} summarize WikiText-103 scaling across $V \in \{10\text{k}, 30\text{k}, 60\text{k}, 100\text{k}\}$ at $40\text{M}$ training tokens on an RTX 5090. Scratch parameter count grows linearly from $11.23\text{M}$ to $80.44\text{M}$, while Pure IsoLM remains fixed at $\mathbf{4.77\text{M}}$ ($16.9\times$ smaller at $V=100\text{k}$). At $V=100\text{k}$, Pure IsoLM achieves higher top-1 accuracy ($32.67\%$ vs.\ $31.94\%$) and reduces rare-word ($\le 15\times$) perplexity by $\mathbf{75.5\times}$ ($41{,}315.8$ vs.\ $3{,}117{,}638.2$). With $4\text{L}$ $d=512$, \texttt{HybridLex32} ($16.66\text{M}$ params) beats $2\text{L}$ Scratch ($26.61\text{M}$) across $V=30\text{k}$ ($31.01$ vs.\ $45.24$ PPL, $37.36\%$ top-1).

\begin{table}[t]
\centering
\small
\caption{WikiText-103 vocabulary-tax scaling ($40\text{M}$ tokens, RTX 5090). Rare PPL measures tokens occurring $1\text{--}15\times$ in training.}
\label{tab:wt_scaling}
\begin{tabular}{@{}lrrrrr@{}}
\toprule
Model & Vocab $V$ & Params & Val PPL & Rare PPL & Top-1 (\%) \\
\midrule
Scratch 2L & 10,000 & 11.23M & \textbf{31.27} & --- & \textbf{34.67} \\
IsoLM Pure 2L & 10,000 & \textbf{4.77M} & 35.89 & --- & 34.64 \\
\midrule
Scratch 2L & 30,000 & 26.61M & 45.24 & --- & 32.79 \\
IsoLM Pure 2L & 30,000 & \textbf{4.77M} & 50.78 & --- & 33.12 \\
\textbf{IsoLM HybridLex32 4L ($d=512$)} & 30,000 & \textbf{16.66M} & \textbf{31.01} & --- & \textbf{37.36} \\
\midrule
Scratch 2L & 60,000 & 49.68M & \textbf{54.93} & --- & \textbf{32.27} \\
IsoLM Pure 2L & 60,000 & \textbf{4.77M} & 64.82 & --- & 32.04 \\
\midrule
Scratch 2L & 100,000 & 80.44M & \textbf{61.72} & 3,117,638.2 & 31.94 \\
IsoLM Pure 2L & 100,000 & \textbf{4.77M} & 64.24 & \textbf{41,315.8} & \textbf{32.67} \\
\bottomrule
\end{tabular}
\end{table}

\subsection{TinyStories Data \& Rare-Token Scaling}
\begin{figure}[t]
\centering
\includegraphics[width=0.95\linewidth]{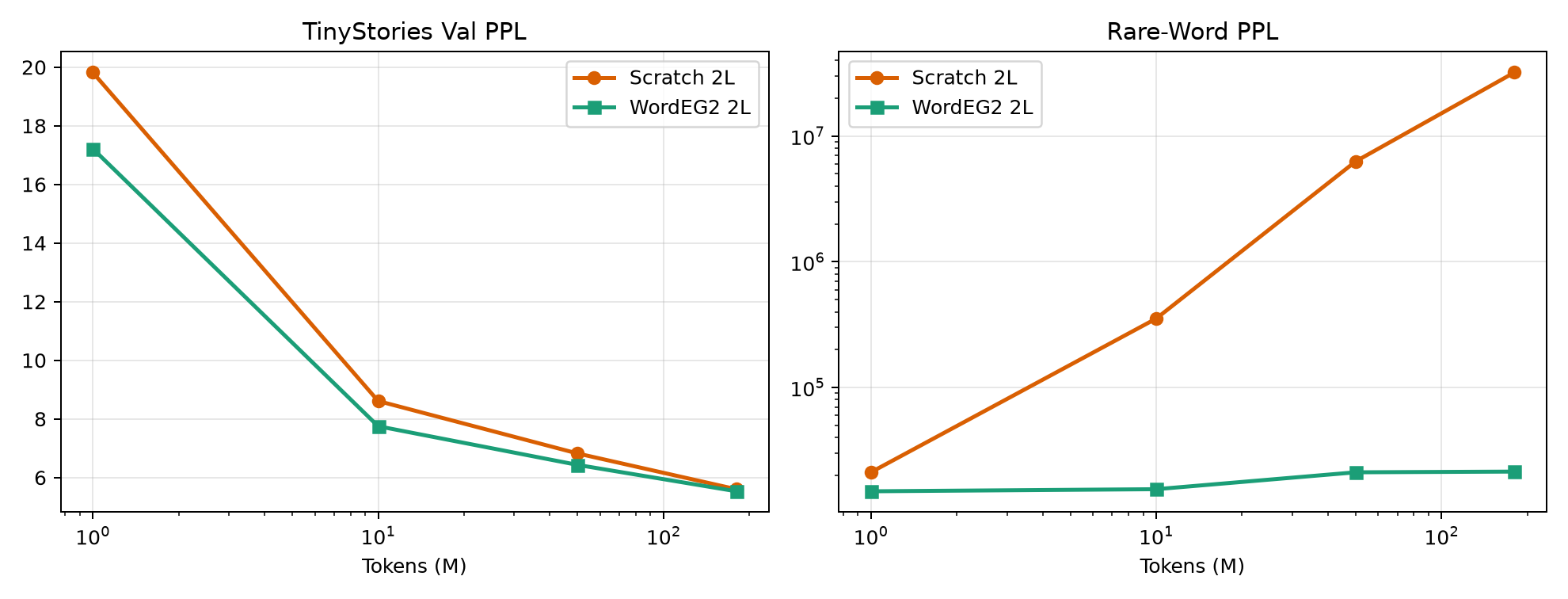}
\caption{TinyStories validation perplexity (left) and tail rare-word perplexity (right, log scale) from $1\text{M}$ to $180\text{M}$ training tokens.}
\label{fig:ts_scaling}
\end{figure}

On TinyStories ($V=24{,}000$, Table~\ref{tab:ts_scaling} and Figure~\ref{fig:ts_scaling}), Pure IsoLM ($4.77\text{M}$) outperforms Scratch ($22.00\text{M}$, $4.6\times$ larger) at every budget from $1\text{M}$ to $180\text{M}$ tokens. Noticeably, Scratch tail perplexity explodes with corpus scale ($21\text{k} \to 32.06\text{M}$ at $180\text{M}$ tokens), whereas IsoLM holds tail perplexity nearly flat ($14.9\text{k} \to 21.4\text{k}$, $\mathbf{1{,}495\times}$ lower) and reaches $\mathbf{4.42}$ PPL / $62.14\%$ top-1 when scaled to $4\text{L}$ $d=512$ ($14.39\text{M}$ params, 2 epochs). In separate $V=14{,}593$ coherence audits, IsoLM improves character-name retention from $25.0\%$ (Scratch) to $66.7\%$.

\begin{table}[t]
\centering
\small
\caption{TinyStories scaling across $1\text{M}$--$180\text{M}$ tokens ($V=24\text{k}$, RTX 5090).}
\label{tab:ts_scaling}
\begin{tabular}{@{}lrrrrr@{}}
\toprule
Model & Tokens & Params & Val PPL & Rare PPL & Top-1 (\%) \\
\midrule
Scratch 2L & 1M & 22.00M & 19.82 & 21,157.2 & 41.13 \\
IsoLM Pure 2L & 1M & \textbf{4.77M} & \textbf{17.22} & \textbf{14,948.4} & \textbf{44.82} \\
\midrule
Scratch 2L & 10M & 22.00M & 8.61 & 353,490.7 & 51.17 \\
IsoLM Pure 2L & 10M & \textbf{4.77M} & \textbf{7.75} & \textbf{15,533.1} & \textbf{53.66} \\
\midrule
Scratch 2L & 50M & 22.00M & 6.82 & 6,287,479.3 & 54.41 \\
IsoLM Pure 2L & 50M & \textbf{4.77M} & \textbf{6.43} & \textbf{21,166.1} & \textbf{56.11} \\
\midrule
Scratch 2L & 180M & 22.00M & 5.60 & 32,060,876.2 & 57.57 \\
IsoLM Pure 2L & 180M & \textbf{4.77M} & \textbf{5.53} & \textbf{21,440.8} & \textbf{58.25} \\
IsoLM Pure 4L ($d=512$, 2 ep) & 180M & 14.39M & \textbf{4.42} & \textbf{6,645.1} & \textbf{62.14} \\
\bottomrule
\end{tabular}
\end{table}

\subsection{Controlled \texorpdfstring{$4\text{L}$ $d=512$}{4L d=512} Ablation Ladder \& Benchmarks}
\begin{figure}[t]
\centering
\includegraphics[width=\linewidth]{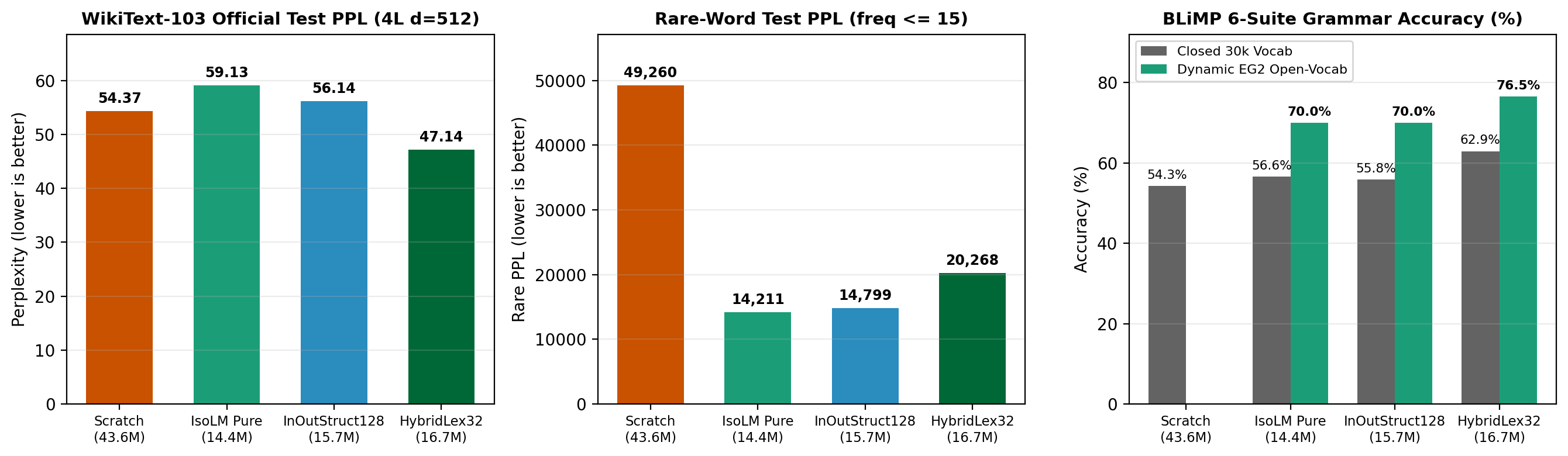}
\caption{Controlled $4\text{L}$ $d=512$ evaluations: WikiText-103 official test PPL (left), rare-word test PPL (center), and BLiMP closed vs.\ dynamic EG2 open-vocab accuracy (right).}
\label{fig:p3_bench}
\end{figure}

Table~\ref{tab:p3_ladder}, Table~\ref{tab:blimp}, and Figure~\ref{fig:p3_bench} present the complete controlled $4\text{L}$ $d=512$ comparison on WikiText-103 ($10\text{M}$ tokens, $V=30\text{k}$) together with external evaluations on official WikiText-103 test, OpenAI LAMBADA ($1{,}500$ examples, $388$ OOV targets, $4{,}062$ dynamic EG2 OOV words), and $6$ BLiMP syntax minimal-pair suites.

Key findings from the controlled ablation ladder:
\begin{enumerate}
    \item \textbf{Pure semantic manifold (\texttt{Pure IsoLM}, $14.39\text{M}$):} With $3.03\times$ fewer parameters than \texttt{Scratch} ($43.60\text{M}$), Pure IsoLM achieves $3.47\times$ better test rare-word perplexity ($14{,}211.46$ vs.\ $49{,}260.02$) and higher test top-1 accuracy ($32.67\%$ vs.\ $31.90\%$).
    \item \textbf{Structural \& symmetric adapters (\texttt{InOutStruct128}, $15.67\text{M}$):} Adding $512$-wide input/output adapters and $128$ structural overrides recovers $2.99$ test PPL ($59.13 \to 56.14$) with zero open-class lexical weights and reaches the highest closed LAMBADA accuracy ($1.53\%$ vs.\ Scratch $0.33\%$).
    \item \textbf{Hybrid lexical residual (\texttt{HybridLex32}, $16.66\text{M}$):} Still $2.62\times$ smaller than Scratch, this variant beats Scratch decisively on official test PPL ($47.14$ vs.\ $54.37$, $-7.23$ PPL), test rare PPL ($20{,}268.50$, $2.43\times$ better), and top-1 ($33.01\%$).
    \item \textbf{Dynamic OOV syntax jump on BLiMP:} Allowing EG2 to encode unseen words dynamically lifts 6-suite BLiMP mean accuracy from $54.3\%$ (Scratch) and $56.6\%$ (Pure closed) to $\mathbf{70.0\%}$ (Pure \& InOutStruct open) and $\mathbf{76.5\%}$ (\texttt{HybridLex32} open, including $93.7\%$ determiner-noun and $90.7\%$ irregular verb agreement). On LAMBADA, appending $4{,}062$ OOV embeddings lowers perplexity across all IsoLM models (e.g., $21{,}189.59 \to 17{,}224.59$ with $10$ OOV targets rescued on \texttt{HybridLex32}), though open-softmax normalization over $+4{,}062$ competitors slightly trades top-1 argmax precision ($1.53\% \to 1.33\%$).
\end{enumerate}

\begin{table}[t]
\centering
\scriptsize
\setlength{\tabcolsep}{4pt}
\caption{Controlled $4\text{L}$ $d=512$ WikiText-103 ($10\text{M}$ tokens, $V=30\text{k}$) ladder and official Test / LAMBADA / BLiMP means.}
\label{tab:p3_ladder}
\resizebox{\linewidth}{!}{
\begin{tabular}{@{}lrrrrrrr@{}}
\toprule
Variant & Params & Val PPL & Test PPL & Test Rare & Top-1 / Top-5 & LAMBADA PPL (C / O) & BLiMP (C / O \%) \\
\midrule
Scratch 4L $d=512$ & 43.60M & 54.92 & 54.37 & 49,260.02 & 31.90 / 53.87 & 50,876.5 / --- & 54.3 / --- \\
IsoLM Pure 4L & \textbf{14.39M} & 61.61 & 59.13 & \textbf{14,211.46} & 32.67 / 54.40 & 22,547.5 / 18,954.3 & 56.6 / 70.0 \\
IsoLM InOutStruct128 & \textbf{15.67M} & 58.39 & 56.14 & 14,798.70 & 32.91 / 54.64 & 21,317.1 / 17,861.9 & 55.8 / 70.0 \\
IsoLM HybridLex32 & \textbf{16.66M} & \textbf{48.73} & \textbf{47.14} & 20,268.50 & \textbf{33.01 / 55.25} & 21,189.6 / \textbf{17,224.6} & \textbf{62.9 / 76.5} \\
\bottomrule
\end{tabular}}
\end{table}

\begin{table}[t]
\centering
\scriptsize
\caption{BLiMP 6-suite accuracy (\%): Closed $30\text{k}$ vocabulary / Dynamic EG2 Open-Vocab.}
\label{tab:blimp}
\begin{tabular}{@{}lrrrr@{}}
\toprule
BLiMP Suite & Scratch 4L & Pure IsoLM 4L & InOutStruct 4L & HybridLex32 4L \\
\midrule
Anaphor gender agreement & 67.3 & 82.7 / \textbf{91.0} & 74.7 / 85.3 & 74.0 / 90.3 \\
Determiner-noun agreement & 75.3 & 82.7 / 93.3 & 81.7 / 92.7 & 84.3 / \textbf{93.7} \\
Distractor agreement (rel.) & 27.7 & 31.7 / 64.3 & 35.0 / \textbf{69.0} & 30.0 / 64.0 \\
Irregular past participle & 71.3 & 60.7 / 57.3 & 64.3 / 63.7 & \textbf{90.3 / 90.7} \\
NPI present & 37.3 & 33.0 / 37.0 & 30.0 / 32.7 & \textbf{46.0} / 42.3 \\
Regular plural S-V agreement & 47.0 & 49.0 / 77.3 & 49.0 / 76.7 & 53.0 / \textbf{78.0} \\
\midrule
Mean Accuracy & 54.3 & 56.6 / 70.0 & 55.8 / 70.0 & \textbf{62.9 / 76.5} \\
\bottomrule
\end{tabular}
\end{table}

\subsection{Zero-Shot Out-of-Vocabulary Insertion \& Bias Audit}
Unlike discrete softmax models, Pure IsoLM accommodates unseen nouns at inference time by encoding them with \texttt{EmbeddingGemma-2} and projecting via $(\boldsymbol{\mu}, W_{\text{ZCA}})$. On \texttt{IsoLM-WT103-Pure-4L} ($V=30{,}000$), appending unseen OOV tokens yields immediate contextual retrieval without weight updates: \texttt{submersible} ranks $29/30{,}003$ ($0.533\%$ next-token probability alongside \emph{boat}, \emph{ship}, \emph{submarine}), \texttt{exoplanet} ranks $238/30{,}003$, and \texttt{bioluminescence} ranks $339/30{,}003$. 

In an equal-depth $4\text{L}$ $d=512$ TinyStories control ($5.2\text{M}$ tokens, $V=16{,}041$), Pure IsoLM ($14.39\text{M}$) outperforms Scratch ($29.29\text{M}$, $2.03\times$ larger) cleanly across perplexity ($7.01$ vs.\ $7.43$), rare-word perplexity ($5{,}460.28$ vs.\ $82{,}658.81$, a $15.1\times$ reduction), and top-1 accuracy ($55.58\%$ vs.\ $53.56\%$). Evaluating zero-shot insertion unboosted on the converged $4\text{L}$ model places unseen protagonist name \texttt{Zephyr} at \textbf{rank $7 / 16{,}043$} (and \texttt{lighthouse} at rank $89 / 16{,}043$). Our diagnostic audit quantifies why unseen proper nouns still face a logit hurdle: \texttt{bias\_mlp} assigns seen protagonist names (\emph{Lily, Tim, Sam, Ben, Mia, Max}) a mean prior of $+1.459$ versus $+0.259$ for newly injected unseen names ($+1.20$ logit gap), confirming that prior-frequency separation rather than semantic direction accounts for the remaining OOV ranking margin.

\section{Limitations and Future Work}
\begin{enumerate}
    \item \textbf{Vocabulary matrix compute:} While Pure IsoLM eliminates per-word learned parameters, full softmax evaluation still computes dot products against $V$ normalized targets unless approximated via cluster routing (C2F $K=256$ top-32 retains $93.99\%$ recall).
    \item \textbf{Proper-noun OOV priors:} Arbitrary unseen proper names receive lower unigram frequency priors from \texttt{bias\_mlp} than trained character names ($+0.259$ vs.\ $+1.459$ in TinyStories $4\text{L}$), motivating lightweight prior-calibration rules when boosting novel named entities.
    \item \textbf{Future directions:} Extending IsoLM from word tokenization to subword/multi-token phrase concept banks and testing billion-token pretraining corpora.
\end{enumerate}

\section{Conclusion}
We presented \textbf{IsoLM}, demonstrating that contrastive embedding geometry—once restored to isotropy via ZCA whitening and hypersphere normalization—serves as an effective, parameter-free predictive manifold for small language models, cutting rare-word perplexity by orders of magnitude while supporting zero-shot out-of-vocabulary expansion.

\bibliographystyle{plainnat}
\bibliography{refs}

@article{bathula2026embeddings,
  title={Embeddings Are Overpriced? A Frozen 16 MB Vocabulary for Small and Ternary Language Models},
  author={Bathula, Saikiran},
  journal={arXiv preprint arXiv:2610.22428},
  year={2026}
}

@article{vera2025embeddinggemma,
  title={EmbeddingGemma: Powerful and Lightweight Text Representations},
  author={Schechter Vera, Henrique and Dua, Sahil and Zhang, Biao and Salz, Daniel and Mullins, Ryan and others},
  journal={arXiv preprint arXiv:2509.20354},
  year={2025}
}

@article{vera2026embeddinggemma2,
  title={EmbeddingGemma 2: Unified and Efficient Multimodal Representations},
  author={Schechter Vera, Henrique and Dua, Sahil and Andonov, Jovan and Smoot, Sara and Russo, Sebastian and others},
  journal={arXiv preprint arXiv:2610.37364},
  year={2026}
}

@article{su2021whitening,
  title={Whitening Sentence Representations for Better Semantics and Faster Retrieval},
  author={Su, Jianlin and Cao, Jiarun and Liu, Weijie and Ou, Yangyiwen},
  journal={arXiv preprint arXiv:2103.15316},
  year={2021}
}

@inproceedings{ethayarajh2019contextual,
  title={How Contextual are Contextualized Word Representations? Comparing the Geometry of {BERT}, {ELMo}, and {GPT-2} Embeddings},
  author={Ethayarajh, Kawin},
  booktitle={Proceedings of the 2019 Conference on Empirical Methods in Natural Language Processing (EMNLP-IJCNLP)},
  pages={55--65},
  year={2019}
}

@inproceedings{gao2019representation,
  title={Representation Degeneration Problem in Training Natural Language Generation Models},
  author={Gao, Jun and He, Di and Tan, Xu and Qin, Tao and Wang, Liwei and Liu, Tie-Yan},
  booktitle={International Conference on Learning Representations (ICLR)},
  year={2019}
}

@inproceedings{kumar2019von,
  title={Von Mises-Fisher Loss for Training Sequence to Sequence Models with Continuous Outputs},
  author={Kumar, Sachin and Tsvetkov, Yulia},
  booktitle={International Conference on Learning Representations (ICLR)},
  year={2019}
}

@inproceedings{press2017using,
  title={Using the Output Embedding to Improve Language Models},
  author={Press, Ofir and Wolf, Lior},
  booktitle={Proceedings of the 15th Conference of the European Chapter of the Association for Computational Linguistics (EACL)},
  pages={157--163},
  year={2017}
}

@inproceedings{baevski2019adaptive,
  title={Adaptive Input Representations for Neural Language Modeling},
  author={Baevski, Alexei and Auli, Michael},
  booktitle={International Conference on Learning Representations (ICLR)},
  year={2019}
}

@inproceedings{kusupati2022matryoshka,
  title={Matryoshka Representation Learning},
  author={Kusupati, Aditya and Bhatt, Gantavya and Rege, Aniket and Wallingford, Matthew and Sinha, Aditya and Ramanujan, Vivek and Howard-Snyder, William and Chen, Kaifeng and Kakade, Sham and Jain, Prateek and Farhadi, Ali},
  booktitle={Advances in Neural Information Processing Systems (NeurIPS)},
  volume={35},
  pages={30233--30249},
  year={2022}
}

@inproceedings{merity2017pointer,
  title={Pointer Sentinel Mixture Models},
  author={Merity, Stephen and Xiong, Caiming and Bradbury, James and Socher, Richard},
  booktitle={International Conference on Learning Representations (ICLR)},
  year={2017}
}

@article{eldan2023tinystories,
  title={TinyStories: How Small Can Language Models Be and Still Speak Coherent English?},
  author={Eldan, Ronen and Li, Yuanzhi},
  journal={arXiv preprint arXiv:2305.07759},
  year={2023}
}

@article{shao2025calm,
  title={Continuous Autoregressive Language Models},
  author={Shao, Chenze and Li, Darren and Meng, Fandong and Zhou, Jie},
  journal={arXiv preprint arXiv:2510.27688},
  year={2025}
}

@article{warstadt2020blimp,
  title={{BLiMP}: The Benchmark of Linguistic Minimal Pairs for English},
  author={Warstadt, Alex and Parrish, Alicia and Liu, Haokun and Mohananey, Anhad and Peng, Wei and Wang, Sheng-Fu and Bowman, Samuel R.},
  journal={Transactions of the Association for Computational Linguistics},
  volume={8},
  pages={377--392},
  year={2020}
}

@inproceedings{paperno2016lambada,
  title={The {LAMBADA} dataset: Word prediction requiring a broad discourse context},
  author={Paperno, Denis and Kruszewski, Germ{\'a}n and Lazaridou, Angeliki and Pham, Quan Ngoc and Bernardi, Raffaella and Pezzelle, Sandro and Baroni, Marco and Boleda, Gemma and Fern{\'a}ndez, Raquel},
  booktitle={Proceedings of the 54th Annual Meeting of the Association for Computational Linguistics (ACL)},
  pages={1525--1534},
  year={2016}
}

\end{document}